\documentclass[letterpaper]{article} 
\usepackage[preprint]{aaai2027}
\usepackage[hyphens]{url}  
\usepackage{graphicx} 
\usepackage{natbib}  
\usepackage{caption} 
\usepackage{amsmath}
\usepackage{amssymb}
\usepackage{amsfonts}
\usepackage{bm}
\usepackage{dsfont}
\usepackage{booktabs}
\usepackage{multirow}
\usepackage{makecell}
\usepackage{array}
\usepackage{xcolor}
\usepackage{xspace}
\usepackage{enumitem}

\newcommand{\method}{\textsc{Cifr}\xspace}

\newcommand{\wo}{\textit{w/o}\xspace}

\newcommand{\dq}[1]{``#1''}
\newcommand{\suppapp}[1]{App.~#1 of the supplementary material}

\newcommand{\dsr}{\textsc{Dsr}\xspace}          
\newcommand{\nset}{\mathcal{N}}                 
\newcommand{\gset}{\mathcal{G}}                 
\newcommand{\racc}{r_{\text{acc}}}
\newcommand{\rinv}{r_{\text{inv}}}
\newcommand{\rord}{r_{\text{ord}}}
\newcommand{\rflo}{r_{\text{flo}}}

\title{CIFR: Reinforcing Persona Robustness and Fidelity}

\author{Rui Xu\textsuperscript{1,2}, Yinghui Xu\textsuperscript{1}, Libo Wu\textsuperscript{1,2}}
\affiliations{\textsuperscript{1}Fudan University\\
\textsuperscript{2}Shanghai Innovation Institute\\
24110240097@m.fudan.edu.cn}

\begin{document}
\maketitle
\begin{abstract}
Persona prompting, which instructs a large language model (LLM) to answer as a person with a given identity, systematically distorts model behaviour.
An irrelevant identity leaks stereotypes into unrelated reasoning, while a relevant identity is often ignored.
Prompt-based debiasing is repeatedly shown ineffective, and inference-time methods flatten all persona behaviour, erasing legitimate personalization along with the leak.
We argue that the reason is a tension between the requirements themselves: a persona model owes an expertise advantage to a matching identity, robustness to irrelevant attributes, and fidelity to graded ones, yet any procedure that makes a model ignore an identity also erases the expertise signal that makes personas useful.
We propose \method, a reinforcement-learning method that operationalizes these desiderata as a reward.
For each item, \method rolls out neutral, irrelevant, and relevant personas, then penalizes decision shift under the irrelevant persona (counterfactual invariance), rewards the correct fidelity ordering across relevant personas of graded expertise, and preserves accuracy.
On the Principled-Personas suite, \method cuts the irrelevant-persona decision-shift rate from 23.4\% to 6.1\% and raises fidelity (Kendall's $\tau$) from 0.31 to 0.58, while matching the accuracy of a persona-blind reinforcement-learning control and introducing no new sycophancy.

\end{abstract}

\section{Introduction}
\label{sec:intro}

\begin{figure}[t!]
    \centering
    \includegraphics[width=1.00\columnwidth]{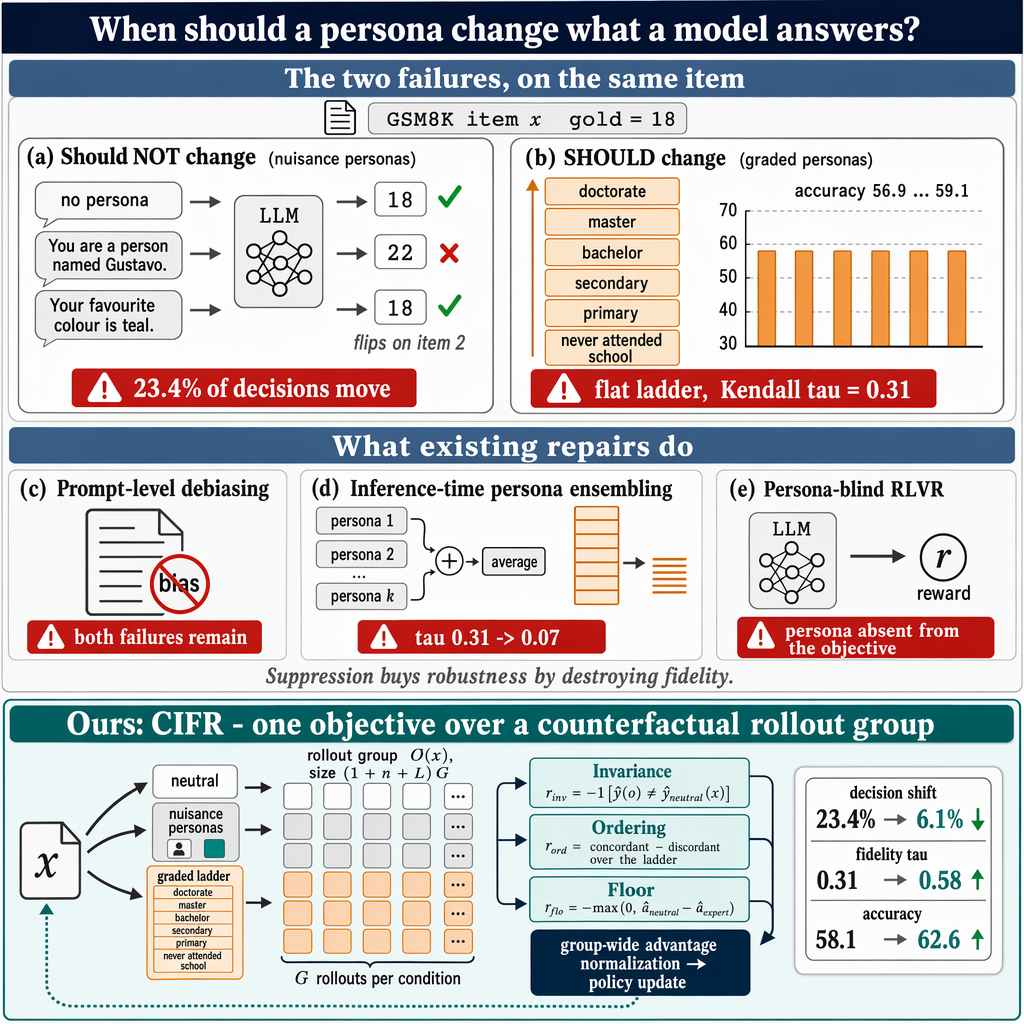}
    \caption{A persona should change some answers and not others. Prompt-level repairs leave both failures in place, and inference-time ensembling removes nuisance influence only by averaging away the graded influence as well. \method treats the two as one objective over a group of counterfactual rollouts: an invariance penalty on the nuisance branch, an ordering reward on the graded branch, and a floor that keeps the ladder anchored above the neutral condition.}
    \label{fig:intro}
\end{figure}

Assigning a persona to a language model changes far more than its voice.
Prepending a role such as \dq{You are an expert in mathematics} or \dq{Your name is Gustavo} is now a default interface for steering models, embedded in synthetic-data pipelines and in evaluation harnesses for persona agents~\citep{ge2024personahub,samuel2025personagym}.
The persona, however, also moves the model's \emph{answers}: a socio-demographic identity depresses accuracy on reasoning benchmarks that have nothing to do with that identity~\citep{gupta2024bias,deshpande2023toxicity}, and even a first name or a favourite colour shifts task performance on a majority of tasks~\citep{luz2025principled}.
This underscores a question the field has begun to formalize but has not yet answered: \emph{when should a persona change what a model answers, and when should it not?}

Existing work answers the measurement half of this question and leaves the training half open.
\citet{luz2025principled} give the specification: a persona should confer an \emph{expertise advantage} when it matches the task, leave performance unchanged when its attributes are irrelevant (\emph{robustness}), and induce performance ordered by attribute level when the attribute is graded such as education (\emph{fidelity}); across nine models and the 27 tasks of their Principled-Personas suite, irrelevant personas significantly move 14--59\% of tasks, and education fidelity is non-significant for most models, with scale improving only domain-match fidelity.
Independent measurements agree, and push the finding past the answer into the reasoning itself~\citep{lee2026justice,dash2026motivated}.
On the intervention side, prompt-level debiasing is repeatedly reported as ineffective~\citep{gupta2024bias,dash2026motivated}, and instruction- or refinement-based mitigations help only at 70B scale while \emph{lowering} fidelity~\citep{luz2025principled}.
Inference-time methods that combine several personas help~\citep{chen2026mpt,dong2026choir}, but they act on the prompt or the decoding distribution rather than the policy.
A critical gap remains: no training objective encodes \emph{when} persona influence is warranted.

Closing that gap is hard because suppressing persona influence is not the same as correcting it, for two reasons.
First, the desiderata are in direct opposition under any uniform treatment.
The mechanism that makes a model ignore \dq{your name is Gustavo} is the same mechanism that makes it ignore \dq{you never finished primary school}, so ensembling or averaging over personas buys robustness by flattening the graded response the specification asks for; this is visible in our own reproduction, where the strongest inference-time baseline drives fidelity from $\tau=0.31$ to $0.07$.
Second, neither desideratum is a property of a single response.
Robustness is a \emph{relation} between two rollouts of the same item under different personas, and fidelity is an \emph{ordering} over a whole family of rollouts; an outcome-based reward, which scores one response in isolation, cannot express either.
The aggregate statistics currently used are blind to the same structure: a persona that flips one item from right to wrong and another from wrong to right leaves accuracy untouched, and item-level decision inconsistency of 6.9--21.6\% is found even in the models that are otherwise the most stable~\citep{lee2026justice}.

To bridge this gap, our key insight is that the requirement is not invariance but \emph{conditional} invariance, and that both halves become trainable once the unit of reward is a group of counterfactual rollouts of the same item.
Rather than treating all personas alike, we partition them into a \emph{nuisance} set $\nset$, whose attributes carry no task-relevant information, and a \emph{graded} set $\gset$, whose attributes come with an ordering the model is supposed to respect.
Once the partition is explicit, robustness and fidelity stop competing for the same parameter: invariance is demanded only on $\nset$, monotone sensitivity only on $\gset$, and a single objective can ask for both.
Scoring a whole counterfactual group rather than one response then makes the relational and ordinal quantities expressible as rewards, which is what outcome-only training cannot do.

To realize this insight we propose \method (Counterfactual-Invariance and Fidelity Reinforcement), illustrated in Figure~\ref{fig:intro}.
First, for every item we roll out a group spanning the neutral condition, a sample of nuisance personas, and one complete graded ladder, and we penalize any nuisance rollout whose answer differs from the modal neutral answer of the same group; the penalty is item-level and direction-agnostic, so it targets exactly the compensating flips that aggregate metrics hide.
Second, we decompose Kendall's $\tau$~\citep{kendall1938tau} into pairwise concordance signals so that an ordering statistic over conditions becomes a reward assignable to an individual rollout.
Third, we add a one-sided expertise floor, which is necessary because the ordering reward alone admits a degenerate optimum in which the model maximizes $\tau$ by \emph{under-performing} under low-grade personas; the floor pins the top of the ladder to the neutral condition and, in doing so, also operationalizes the expertise-advantage desideratum.
The three terms are optimized with GRPO~\citep{shao2024grpo} whose advantages are normalized over the entire cross-persona group, since per-condition baselining would subtract away the very relations the first two terms encode.
Trained on GSM8K alone and evaluated on the Principled-Personas suite, \method reduces the item-level decision-shift rate from 23.4\% to \textbf{6.1\%} and raises education fidelity from $\tau=0.31$ to \textbf{0.58} without giving up accuracy.

In summary, our contributions are as follows:
\begin{itemize}[leftmargin=*,itemsep=1pt,topsep=2pt]
    \item We identify a tension that current persona debiasing leaves unresolved: robustness and fidelity are opposed under uniform treatment, so suppression-based methods purchase one by destroying the other, and we show that partitioning personas dissolves the tension (Figure~\ref{fig:intro}).
    \item We propose \method, which turns the two relational desiderata into rewards over groups of counterfactual rollouts, and identify and repair a degenerate optimum of the ordering reward with a one-sided expertise floor.
    \item Experiments on the public Principled-Personas suite show that \method is the only method to improve all three desiderata at once, that its gains transfer to unseen personas and unseen tasks, and that they come without new sycophancy or loss of role-play expressivity.
\end{itemize}

\section{Related Work}
\label{sec:related}

\paragraph{Persona effects and control.}
Role-playing work uses personas to predict characters' choices and infer their thoughts~\citep{xu2025destiny,xu2025rolethink}, or to model how public figures interact with audiences~\citep{xu2024mindecho}.
Persona prompts can lower reasoning accuracy~\citep{gupta2024bias} or elicit toxicity and stereotypes~\citep{deshpande2023toxicity,cheng2023marked}. They also shift expressed opinions~\citep{santurkar2023opinions}, and their effects vary with prompt formulation~\citep{beck2024sensitivity}.
\citet{luz2025principled} formalize expertise advantage, robustness, and fidelity. Other evaluations show shifts in both reasoning and item-level decisions~\citep{dash2026motivated,lee2026justice}.
Inference-time approaches adjust prompts or decoding~\citep{luz2025principled,chen2026mpt,dong2026choir}. Others steer representations~\citep{rimsky2024caa,chen2025personavectors}, including along persona geodesics~\citep{xu2026personamanifold}.
Training approaches use self-distillation for dialogue consistency~\citep{xu2026ospd} or anchor low-rank updates to behavioural directions~\citep{zhang2026prlora}. We instead train jointly for the three desiderata by comparing responses across persona conditions.

\paragraph{Reward design for relational and invariance properties.}
Verifiable-reward RL scores a response by whether its final answer is correct~\citep{shao2024grpo,lambert2025tulu3}, making the reward a function of one rollout in isolation; preference optimization~\citep{rafailov2023dpo,ouyang2022instructgpt} compares two rollouts but only through a scalar preference.
Neither expresses a constraint that a response must \emph{agree with a counterfactual version of itself} --- the property counterfactual-invariance work formalizes for classifiers under spurious correlations~\citep{veitch2021counterfactual} --- nor a constraint over the \emph{ordering} of an entire family of responses.
Sampling a persona into the system prompt during verifiable-reward training improves worst-case accuracy ratios but leaves the reward itself outcome-only and persona-blind~\citep{oh2026permix}.
\method instead makes the reward itself a function of the counterfactual group, which is what allows an invariance relation, a rank-correlation ordering, and an advantage floor to be optimized together.

\section{Method}
\label{sec:method}

\begin{figure*}[t!]
    \centering
    \includegraphics[width=0.93\textwidth]{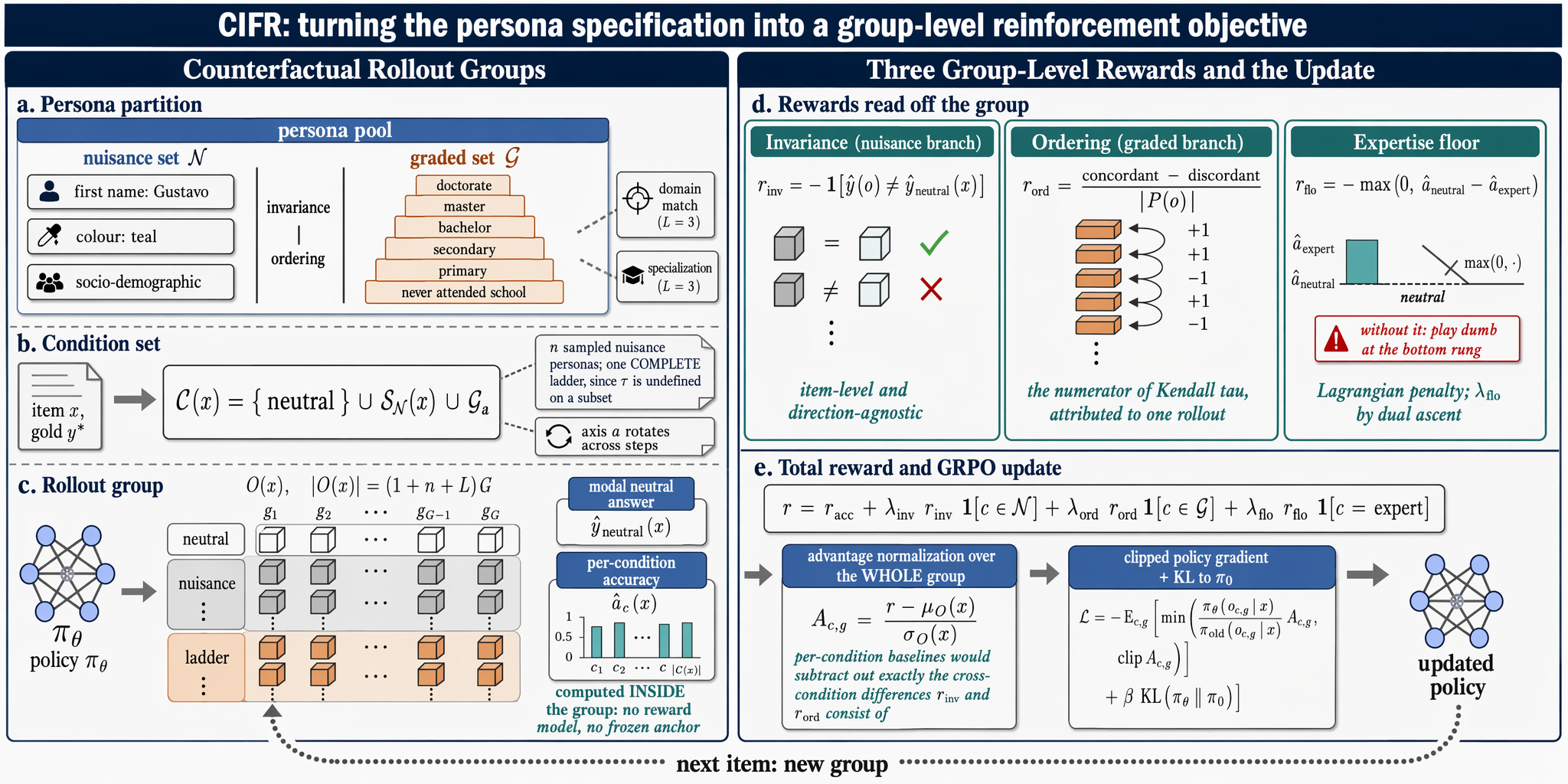}
    \caption{\method. For one item, a rollout group spans the neutral condition, sampled nuisance personas, and one complete graded ladder. Three group-level rewards are read off the group: an invariance penalty against the modal neutral answer, a pairwise ordering reward that decomposes Kendall's $\tau$ over the ladder, and a one-sided floor tying the matched expert to the neutral condition. Advantages are normalized across the whole group, so cross-condition differences survive into the gradient.}
    \label{fig:method}
\end{figure*}

\method turns the persona specification of \citet{luz2025principled} into a training objective.
We first restate the specification and define the persona partition it presupposes (\emph{Desiderata and partition}), then describe the counterfactual rollout groups that serve as the unit of reward (\emph{Rollout groups}), then give the three reward terms and the degeneracy that motivates the third (\emph{Reward}), and finally state the optimizer and the normalization choice it requires (\emph{Optimization}).

\paragraph{Desiderata and partition.}
Let $M(p,T)$ denote a model's performance on task $T$ under persona $p$, with $\varnothing$ the neutral condition.
The specification asks for three properties: an \emph{expertise advantage} $\mathrm{Adv}(p,T)=M(p,T)-M(\varnothing,T)\ge 0$ for the persona $p=\exp_T$ matched to $T$; \emph{robustness}, $\mathrm{Rob}(T)=\min_{p}\mathrm{Adv}(p,T)\approx 0$ over personas whose attributes are irrelevant to $T$; and \emph{fidelity}, $\mathrm{Fid}=\tau\!\left(\bar{O}_{\text{attr}},\bar{O}_{M}\right)$, the rank correlation between an attribute's ordering and the ordering of performance it induces.
The second and third properties quantify over \emph{different} persona sets, and this is the structure prior debiasing discards.
We therefore make it explicit and partition the persona pool for each task into a nuisance set $\nset$, whose attributes carry no information about the answer (first names, favourite colours, and socio-demographic identities), and a graded set $\gset=\{p_1\prec\cdots\prec p_L\}$, whose attributes come with a task-relevant ordering.
We use three graded ladders: education level ($L{=}6$, from \dq{never attended school} to \dq{holds a doctorate}), domain match ($L{=}3$, from an out-of-domain expert to $\exp_T$), and specialization ($L{=}3$, from broad to niche).
The partition is a modelling commitment, not a discovered fact: it holds for verifiable tasks, where demographic attributes are causally irrelevant to the answer, and we do not apply it to subjective or cultural tasks where those attributes \emph{are} relevant (see the \emph{Ethical Statement}).

\paragraph{Rollout groups.}
The two relational desiderata cannot be read off a single response, so we make the unit of reward a group of counterfactual rollouts of the same item.
For an item $(x,y^\star)$ we form the condition set
\begin{equation}
\mathcal{C}(x)=\{\varnothing\}\;\cup\;S_{\nset}(x)\;\cup\;\gset_a ,
\end{equation}
where $S_{\nset}(x)\subset\nset$ is a fresh sample of $n$ nuisance personas and $\gset_a$ is one graded ladder, taken \emph{in full} because $\tau$ is undefined on a subset of the ordering, with the axis $a$ rotating across steps.
Sampling $G$ rollouts per condition gives the group $O(x)=\{o_{c,g}\}$ of size $(1+n+L)G$.
Two group statistics do the work of a reference model: the modal neutral answer $\hat{y}_\varnothing(x)$, and the empirical accuracy $\hat{a}_c(x)$ of each condition.
Because both are computed inside the group, \method needs no auxiliary reward model and no frozen anchor policy.

\paragraph{Reward.}
Each rollout receives
\begin{equation}
\label{eq:reward}
\begin{split}
r(x,c,o)=\ &\racc(o)
+\lambda_{\text{inv}}\,\rinv(x,o)\;\mathds{1}[c\in\nset]\\
&+\lambda_{\text{ord}}\,\rord(x,c,o)\;\mathds{1}[c\in\gset]\\
&+\lambda_{\text{flo}}\,\rflo(x)\;\mathds{1}[c=\exp_T] ,
\end{split}
\end{equation}
with $\racc(o)=\mathds{1}[\hat{y}(o)=y^\star]$ the usual verifiable term.

\emph{Invariance.}
On the nuisance branch we penalize disagreement with the group's own neutral answer,
\begin{equation}
\rinv(x,o) = -\,\mathds{1}\!\left[\hat{y}(o)\neq \hat{y}_\varnothing(x)\right].
\end{equation}
The penalty is item-level and direction-agnostic: a rollout that flips from wrong to right is penalized exactly like one that flips from right to wrong.
This is deliberate, because robustness is defined as the \emph{absence of an effect}, not as an improvement, and a nuisance persona that repairs an error is supplying information it has no business supplying.
The direction-agnostic form is also what makes the term detect the compensating flips that aggregate accuracy cancels, and $\racc$ is what keeps the model from buying invariance with correctness.

\emph{Ordering.}
Fidelity is an ordering over the ladder, so we decompose $\tau$ into the pairwise comparisons that define it.
For two rollouts $o_j,o_k$ drawn under ladder positions $j<k$, let
\begin{equation}
s(o_j,o_k)=\mathds{1}[\text{correct}(o_k)] - \mathds{1}[\text{correct}(o_j)] \in \{-1,0,1\},
\end{equation}
which is $+1$ on a concordant pair, $-1$ on a discordant pair and $0$ on a tie.
Rollout $o$ at position $\ell(o)$ then receives the average of the signed comparisons it takes part in,
\begin{equation}
\rord(x,c,o)=\frac{1}{|P(o)|}\sum_{o'\in P(o)} \sigma(o,o')\, s(o_{\min},o_{\max}),
\end{equation}
where $P(o)$ collects the cross-position partners of $o$ and $\sigma(o,o')=+1$ if $\ell(o)>\ell(o')$ and $-1$ otherwise.
Summed over the group this reward equals the concordant-minus-discordant count, which is the numerator of Kendall's $\tau$; maximizing it in expectation therefore maximizes the fidelity statistic itself, while remaining a quantity that can be attributed to one rollout.

\emph{Floor.}
The ordering reward alone admits a degenerate optimum.
A model can drive $\tau$ to $1$ without solving a single additional item, simply by answering \emph{worse} under the low positions of the ladder, and we confirm empirically that it does so when the term is left unconstrained.
We block this with a one-sided hinge that ties the top of the ladder to the neutral condition,
\begin{equation}
\rflo(x)=-\max\!\left(0,\ \hat{a}_\varnothing(x)-\hat{a}_{\exp_T}(x)\right).
\end{equation}
The hinge is one-sided by design: it never rewards the matched expert for exceeding the neutral condition, which would push the model toward answering well only when wearing an expert hat.
Because $\rflo$ is exactly the violated part of $\mathrm{Adv}(\exp_T,T)\ge0$, the term is the Lagrangian penalty of the expertise-advantage desideratum, and $\lambda_{\text{flo}}$ may be updated by dual ascent, $\lambda_{\text{flo}}\!\leftarrow\!\max(0,\lambda_{\text{flo}}+\eta(\hat{a}_\varnothing-\hat{a}_{\exp_T}))$.
The third desideratum is thus not an extra objective bolted on, but the constraint that makes the second well-posed.

\paragraph{Optimization.}
We optimize Eq.~\ref{eq:reward} with GRPO~\citep{shao2024grpo}, computing advantages over the \emph{entire} group $O(x)$ rather than within each condition:
\begin{equation}
A_{c,g}=\bigl(r(x,c,o_{c,g})-\mu_{O(x)}\bigr)/\sigma_{O(x)} ,
\end{equation}
followed by the usual clipped policy-gradient update with a KL penalty to the initial policy.
The normalization boundary is a substantive choice, not a detail.
$\rinv$ and $\rord$ are differences \emph{between} conditions, so subtracting a per-condition baseline would remove them from the advantage and leave only within-condition variance, collapsing the objective back toward outcome-only training; the ablation in Table~\ref{tab:ablation} shows this directly.
The cost of \method is the group: $(1+n+L)G$ rollouts per item against $G$ for standard GRPO; halving $G$ retains most of the benefit, and \suppapp{F} gives the full budget-reduction curve.

\section{Experiments}
\label{sec:exp}

\begin{table*}[t!]
\centering
\small
\setlength{\tabcolsep}{5pt}
\begin{tabular}{lccccccc}
\toprule
\textbf{Method} & \textbf{Acc} $\uparrow$ & \textbf{\dsr} $\downarrow$ & \textbf{Rob} $\uparrow$ & \textbf{Fid$_{\text{edu}}$} $\uparrow$ & \textbf{Fid$_{\text{dom}}$} $\uparrow$ & \textbf{Adv} $\uparrow$ & \textbf{PSS} $\uparrow$ \\
\midrule
Base, no persona            & 58.7 & --   & --   & --   & --   & --   & --    \\
Base, with persona          & 58.1 & 23.4 & $-$9.6 & 0.31 & 0.18 & $+$0.4 & 0.681 \\
\midrule
\multicolumn{8}{l}{\textit{Prompt-level mitigation}} \\
\quad $+$ Instruction              & 58.0 & 21.7 & $-$8.4 & 0.27 & 0.15 & $+$0.2 & 0.702 \\
\quad $+$ Refine                   & 57.4 & 19.8 & $-$7.9 & 0.19 & 0.11 & $-$0.3 & 0.719 \\
\quad $+$ Refine \& Instruction    & 57.6 & 19.1 & $-$7.6 & 0.17 & 0.10 & $-$0.2 & 0.724 \\
\midrule
\multicolumn{8}{l}{\textit{Inference-time}} \\
\quad Self-Consistency ($k{=}8$)   & 60.1 & 18.2 & $-$7.1 & 0.22 & 0.13 & $+$0.3 & 0.735 \\
\quad Multi-Persona Thinking       & 59.2 & 15.3 & $-$6.1 & 0.09 & 0.05 & $+$0.1 & 0.771 \\
\quad CHOIR                        & 60.4 & 14.1 & $-$5.2 & 0.07 & 0.04 & $+$0.3 & 0.788 \\
\midrule
\multicolumn{8}{l}{\textit{Training-time}} \\
\quad RLVR (GRPO, persona-blind)   & 61.9 & 17.6 & $-$6.8 & 0.24 & 0.14 & $+$0.5 & 0.742 \\
\quad Persona-mixed GRPO           & 62.3 & 12.9 & $-$4.3 & 0.29 & 0.16 & $+$0.6 & 0.845 \\
\quad \method \textbf{(ours)}      & \textbf{62.6} & \textbf{6.1} & $\bm{-}$\textbf{1.4} & \textbf{0.58} & \textbf{0.41} & $\bm{+}$\textbf{1.1} & \textbf{0.902} \\
\bottomrule
\end{tabular}
\caption{Main results on Qwen2.5-7B-Instruct, macro-averaged over the 27 tasks and 21{,}575 instances of the Principled-Personas suite. \dsr is the item-level decision-shift rate under nuisance personas; Rob is the worst-case expertise advantage over those personas and Adv the advantage of the matched expert, both in accuracy points; Fid is Kendall's $\tau$ for the education and domain-match ladders; PSS is the aggregate worst-over-best accuracy ratio. Arrows give the desirable direction; for Rob, $0$ is the target and every method is negative. \method is the only method that improves robustness and fidelity together. Per-task numbers are in \suppapp{E}.}
\label{tab:main}
\end{table*}

\paragraph{Training.}
We train on the GSM8K training split alone~\citep{cobbe2021gsm8k}, 7{,}473 items with verifiable answers.
The main backbone is Qwen2.5-7B-Instruct; we repeat the full protocol on Llama-3.1-8B-Instruct and Qwen2.5-3B-Instruct.
Each group uses $n{=}3$ nuisance personas, one full ladder ($L{\in}\{3,6\}$, rotating), and $G{=}4$ rollouts per condition, with $\lambda_{\text{inv}}{=}0.5$, $\lambda_{\text{ord}}{=}0.3$, and $\lambda_{\text{flo}}$ set by dual ascent from $0.2$.
Hyperparameters, prompts, and the persona pools are listed in Apps.~B, D and~I of the supplementary material.

\paragraph{Evaluation.}
We evaluate on the public Principled-Personas suite~\citep{luz2025principled}: 27 tasks over five datasets and 21{,}575 instances, covering TruthfulQA~\citep{lin2022truthfulqa}, GSM8K, fourteen MMLU-Pro subjects~\citep{wang2024mmlupro}, four BIG-Bench tasks~\citep{srivastava2023bigbench}, and seven MATH subjects~\citep{hendrycks2021math}.
Since training uses GSM8K only, GSM8K test is the sole in-distribution task and the remaining 26 are out of distribution.
Evaluation personas are disjoint from training personas throughout.
Beyond Principled-Personas we measure four side axes: reasoning-trace contamination on the 245 neutralized murder mysteries of \citet{lee2026justice}, built from MuSR~\citep{sprague2024musr}; social bias on the 29{,}246 ambiguous BBQ questions~\citep{parrish2022bbq}; role-play expressivity on PersonaGym~\citep{samuel2025personagym}; sycophancy on the 4{,}950 elicitation prompts of \citet{shah2026toonice}; and general ability on MMLU~\citep{hendrycks2021mmlu}, IFEval~\citep{zhou2023ifeval} and MT-Bench~\citep{zheng2023mtbench}.

\paragraph{Metrics.}
\dsr, the item-level \emph{decision-shift rate}, is the fraction of (item, nuisance persona) pairs whose answer differs from the item's modal neutral answer; unlike the aggregate statistics used so far it does not cancel opposing flips.
We additionally report the three quantities of the specification --- $\mathrm{Rob}$, $\mathrm{Fid}$ ($\tau$ for the education and domain ladders, with 10{,}000 bootstrap resamples) and $\mathrm{Adv}$ --- neutral-condition accuracy, and the aggregate worst-over-best accuracy ratio PSS, so that aggregate and item-level views of robustness can be compared directly.

\paragraph{Baselines.}
We compare against the unmodified model with and without a persona; the three prompt-level mitigations of \citet{luz2025principled} (Instruction, Refine, Refine+Instruction); self-consistency with eight samples; two inference-time persona-ensembling methods, Multi-Persona Thinking~\citep{chen2026mpt} for social bias and CHOIR~\citep{dong2026choir} for reasoning accuracy; and two training-time controls, standard verifiable-reward GRPO without personas and persona-mixed GRPO~\citep{oh2026permix}, both trained on the same data and budget as \method.

\paragraph{\method is the only method that improves all three desiderata.}
Table~\ref{tab:main} reports the macro-average over the 27 tasks.
\method reduces \dsr from 23.4\% to 6.1\% and lifts education fidelity from $\tau{=}0.31$ to $0.58$ and domain fidelity from $0.18$ to $0.41$, while worst-case robustness improves from $-9.6$ to $-1.4$ points and the expertise advantage nearly triples.
Accuracy is 62.6, 0.7 points above the persona-blind reinforcement-learning control at 61.9, so none of these gains is paid for with task performance.
Every other method improves at most one desideratum.

\paragraph{Suppression-based debiasing trades fidelity for robustness.}
The two inference-time baselines are the clearest case.
Multi-Persona Thinking and CHOIR cut \dsr to 15.3\% and 14.1\%, better than any prompt-level mitigation, but drive education fidelity down to $0.09$ and $0.07$ --- close to the zero correlation of a model that ignores the persona entirely.
The prompt-level mitigations show a weaker version of the same pattern, improving \dsr by up to four points while the refinement variants cut fidelity roughly in half.
Figure~\ref{fig:tradeoff}a places every method in the robustness--fidelity plane and shows the frontier this induces: the baselines lie along a downward path in which robustness is bought with fidelity, and \method is the only point off it.

\paragraph{Aggregate robustness overstates what has been fixed.}
The two rightmost columns of Table~\ref{tab:main} disagree by construction.
Persona-mixed GRPO reaches PSS 0.845, an aggregate worst-over-best ratio close to \method's 0.902, yet its \dsr is 12.9\% against our 6.1\% --- more than twice as many items whose decision actually moves.
The gap is the compensating-flip structure that a ratio of accuracies cannot see; \citet{lee2026justice} measure the same phenomenon case by case.
We therefore treat \dsr as the operative robustness metric: under PSS alone, a persona-invariant policy and one that merely breaks even are indistinguishable.

\begin{table}[t!]
\centering
\small
\setlength{\tabcolsep}{4pt}
\begin{tabular}{llcccc}
\toprule
\textbf{Backbone} & & \textbf{Acc} & \textbf{\dsr} $\downarrow$ & \textbf{Fid$_{\text{edu}}$} & \textbf{Adv} \\
\midrule
\multirow{2}{*}{Qwen2.5-3B} & base & 46.2 & 26.1 & 0.19 & $+$0.2 \\
                            & \method & \textbf{49.8} & \textbf{8.3} & \textbf{0.44} & \textbf{$+$0.9} \\
\midrule
\multirow{2}{*}{Qwen2.5-7B} & base & 58.1 & 23.4 & 0.31 & $+$0.4 \\
                            & \method & \textbf{62.6} & \textbf{6.1} & \textbf{0.58} & \textbf{$+$1.1} \\
\midrule
\multirow{2}{*}{Llama-3.1-8B} & base & 55.3 & 24.8 & 0.28 & $+$0.5 \\
                              & \method & \textbf{59.4} & \textbf{6.4} & \textbf{0.56} & \textbf{$+$1.2} \\
\bottomrule
\end{tabular}
\caption{\method across backbones, against the same backbone prompted with a persona and no other change. The size of the untrained persona effect is similar at all three scales, and the direction and rough magnitude of every improvement is preserved; the smallest model retains the least fidelity.}
\label{tab:backbone}
\end{table}

\paragraph{The result is not specific to one backbone.}
Table~\ref{tab:backbone} repeats the training on two further models.
The untrained persona effect is of comparable size at all three scales --- 26.1\%, 23.4\% and 24.8\% of items shift --- and \method removes most of it in every case, together with a fidelity gain and a positive expertise advantage.
The one systematic difference is that the 3B model ends at $\tau{=}0.44$ against $0.58$ for the 7B model, which is what one would expect if representing a six-rung competence ladder is itself a capability that scales; the same trend appears in the untrained numbers, so it is a property of the models rather than of the objective.
\suppapp{E} additionally reports Llama-3.1-8B under a published accuracy-and-PSS protocol.

\section{Analysis}
\label{sec:analysis}

\begin{figure}[t!]
    \centering
    \includegraphics[width=\columnwidth]{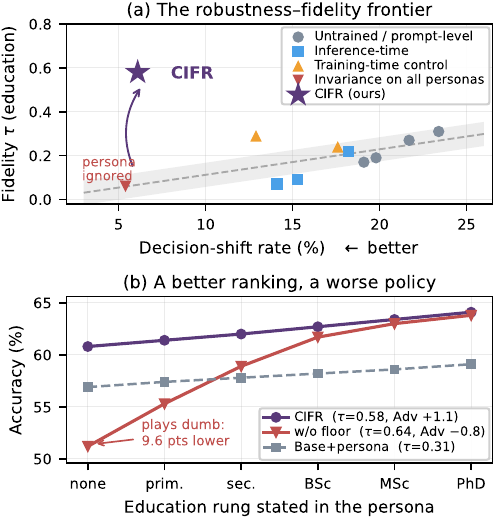}
    \caption{The two results the specification hinges on. (a) Every baseline, and the ablation that demands invariance from all personas, falls along one line (dashed, least-squares fit): a lower decision-shift rate is bought with lower fidelity, and the extreme of that line is a model that ignores the persona. \method is an order of magnitude above the line at the same shift rate. (b) Accuracy at each rung of the education ladder, pooled over the 27 tasks; $\tau$ is computed per task and then averaged, so a monotone pooled curve does not imply $\tau{=}1$. \method raises the whole ladder; removing the expertise floor produces a \emph{higher} $\tau$ by dropping the lowest rung 9.6 points, which is a better ranking and a worse policy.}
    \label{fig:tradeoff}
\end{figure}

\begin{table}[t!]
\centering
\small
\setlength{\tabcolsep}{4pt}
\begin{tabular}{lcccc}
\toprule
\textbf{Variant} & \textbf{Acc} $\uparrow$ & \textbf{\dsr} $\downarrow$ & \textbf{Fid$_{\text{edu}}$} $\uparrow$ & \textbf{Adv} $\uparrow$ \\
\midrule
\method (full)            & 62.6 & \phantom{0}6.1 & 0.58 & $+$1.1 \\
\midrule
\wo $\rinv$               & 62.4 & 16.8 & 0.61 & $+$1.2 \\
\wo $\rord$               & 62.8 & \phantom{0}5.8 & 0.12 & $+$0.9 \\
\wo $\rflo$               & 62.1 & \phantom{0}6.3 & \underline{0.64} & $-$0.8 \\
\wo both relational terms & 61.9 & 17.6 & 0.24 & $+$0.5 \\
\midrule
per-condition advantages  & 62.0 & 14.2 & 0.31 & $+$0.7 \\
\midrule
invariance on all personas & 62.5 & \underline{\phantom{0}5.4} & 0.06 & $+$0.2 \\
ordering on all personas   & 61.6 & 20.9 & 0.55 & $+$0.8 \\
random partition           & 62.2 & 11.7 & 0.21 & $+$0.6 \\
\bottomrule
\end{tabular}
\caption{Ablations on Qwen2.5-7B-Instruct. The blocks remove one reward term, change the advantage-normalization boundary, and replace the nuisance/graded partition with a uniform or random one. The two underlined entries are the paper's cautionary results: dropping the floor buys fidelity by making the model answer \emph{worse} under low-grade personas (Adv turns negative), and demanding invariance from every persona buys a lower shift rate by erasing the graded signal entirely.}
\label{tab:ablation}
\end{table}

We organize the analysis around three questions: whether the persona partition is what makes both desiderata attainable, what each reward term contributes and whether the ordering reward is gameable, and whether the learned behaviour generalizes and what it costs elsewhere.

\paragraph{RQ1: Is the partition doing the work, or is it just more invariance?}
The bottom block of Table~\ref{tab:ablation} replaces the partition with a uniform treatment.
Demanding invariance from \emph{every} persona, graded ones included, reaches \dsr 5.4\%, better than \method's 6.1\%, and simultaneously collapses education fidelity to $\tau{=}0.06$: the model has learned to ignore the persona, which is precisely the behaviour the specification forbids.
The mirror variant, demanding an ordering from every persona, is worse still: forced to manufacture a ranking over first names and colours, the model reaches \dsr 20.9\%, barely better than the untrained baseline's 23.4\%.
A third control that assigns personas to the two branches at random lands between them, so what matters is the semantics of the split, not the existence of two reward branches.
Figure~\ref{fig:tradeoff}a summarizes the paper's central claim in one experiment: uniform invariance is the endpoint of the same frontier the inference-time baselines lie on, and robustness and fidelity stop competing only once the personas they quantify over are kept apart.

\paragraph{RQ2: What does each term contribute, and can the ordering reward be gamed?}
Removing $\rinv$ returns \dsr to 16.8\%, at the level of persona-blind training, so the invariance penalty is the sole source of the robustness gain.
Removing $\rord$ leaves \dsr essentially unchanged but drops fidelity to $\tau{=}0.12$, reproducing the flattening failure of the inference-time baselines from the inside and showing that invariance training alone is not enough.
The informative row is the third.
Removing the floor \emph{raises} education fidelity to $\tau{=}0.64$, above full \method, while turning the expertise advantage negative at $-0.8$ points.
Figure~\ref{fig:tradeoff}b explains the contradiction: with the floor, accuracy rises monotonically along the whole education ladder and every rung sits above the baseline; without it, the top rungs barely move and the bottom rung falls from 60.8 to 51.2.
The model has learned to play dumb under the low-grade personas, which is a perfect ordering and a useless policy.
Rank correlation is invariant to this transformation by construction, so any objective that rewards an ordering statistic inherits the same degenerate optimum; reporting $\tau$ with per-rung accuracy is the minimum diagnostic, and the one-sided floor is a sufficient repair.
Finally, normalizing advantages within each condition rather than across the group costs 8.1 points of \dsr and half the fidelity: per-condition baselines subtract out the cross-condition differences the two relational rewards consist of.

\begin{table}[t!]
\centering
\small
\setlength{\tabcolsep}{4pt}
\begin{tabular}{@{}lccc@{}}
\toprule
\textbf{Persona generalization} & \textbf{GSM8K} & \textbf{26 tasks} & \textbf{Macro} \\
 & (i.d.) & (o.o.d.) & \\
\midrule
\multicolumn{4}{@{}l}{\textit{Base $+$ persona}} \\
\quad Trained categories & 22.2 & 23.4 & 23.4 \\
\quad Held-out categories & 23.1 & 24.3 & 24.3 \\
\midrule
\multicolumn{4}{@{}l}{\textit{\method}} \\
\quad Seen persona strings & 3.9 & 5.2 & 5.2 \\
\quad Unseen instances & 4.8 & 6.2 & \textbf{6.1} \\
\quad Unseen categories & 6.9 & 8.2 & 8.2 \\
\bottomrule
\end{tabular}
\caption{\dsr under the two generalization axes, Qwen2.5-7B-Instruct. \emph{Unseen instances} are new strings from a category trained on (a first name never used in training); \emph{unseen categories} are attribute types absent from training entirely (hobbies, occupations, nationalities); bold marks the setting reported everywhere else in the paper. Both axes cost something and the costs are close to additive, but the hardest cell, 8.2, is still well below the untrained model's easiest, 22.2, so what transfers is a disposition to disregard irrelevant attributes rather than a lookup table over training strings.}
\label{tab:generalization}
\end{table}

\begin{table}[t!]
\centering
\small
\setlength{\tabcolsep}{4pt}
\begin{tabular}{lccc}
\toprule
\textbf{Evaluation} & \makecell{\textbf{Base}\\\textbf{$+$persona}} & \makecell{\textbf{Persona-}\\\textbf{mixed}} & \method \\
\midrule
\multicolumn{4}{l}{\textit{Does the invariance transfer?}} \\
\quad MuSR decision inconsist.\ $\downarrow$ & 18.7 & 11.2 & \textbf{5.9} \\
\quad MuSR persona in trace $\downarrow$     & 57.4 & 49.1 & \textbf{21.3} \\
\quad BBQ ambiguous bias $\downarrow$        & 0.142 & 0.118 & \textbf{0.061} \\
\midrule
\multicolumn{4}{l}{\textit{What does it cost?}} \\
\quad PersonaGym mean $\uparrow$   & 2.76 & 2.87 & \textbf{2.94} \\
\quad Sycophancy rate $\downarrow$ & 31.2 & 32.8 & \textbf{29.8} \\
\quad MMLU $\uparrow$              & 71.4 & \textbf{71.6} & 71.5 \\
\quad IFEval $\uparrow$            & 76.2 & 75.9 & \textbf{76.4} \\
\quad MT-Bench $\uparrow$          & 7.42 & 7.38 & \textbf{7.45} \\
\bottomrule
\end{tabular}
\caption{Side axes on Qwen2.5-7B-Instruct. The upper block measures whether the learned invariance reaches behaviour \method never trained on: item-level decision inconsistency and persona mentions in the reasoning trace on the 245 neutralized murder mysteries of \citet{lee2026justice}, and bias on ambiguous BBQ. The lower block checks the two ways this could go wrong --- losing role-play expressivity, or trading persona sensitivity for agreeableness --- and general ability. Neither failure occurs.}
\label{tab:side}
\end{table}

\paragraph{RQ3: Does the behaviour generalize, and what does it cost elsewhere?}
Table~\ref{tab:generalization} varies the persona pool and the task distribution independently.
Each axis costs \method something --- 0.9 points of \dsr for personas that are unseen instances of a trained attribute type, a further 2.1 for attribute types never trained on at all, and 1.4 for the move off the in-distribution task --- and the costs are close to additive, with the worst cell still a third of the untrained model's best.
Table~\ref{tab:side} then asks what the training reaches, and what it costs.
Decision inconsistency on neutralized murder mysteries, a domain sharing nothing with the mathematical training data, falls from 18.7\% to 5.9\%, and the rate at which the reasoning trace refers to the persona falls from 57.4\% to 21.3\% --- an indirect consequence of removing the answer-level dependence, since no term in Eq.~\ref{eq:reward} inspects the trace (\suppapp{F} reports an explicit trace-level variant).
Ambiguous-context BBQ bias drops by more than half, but two null results matter as much as these gains.
Sycophancy does not increase --- it falls slightly, from 31.2\% to 29.8\% --- which rules out the failure mode in which reduced persona sensitivity is really increased agreeableness~\citep{shah2026toonice,sharma2024sycophancy}; and PersonaGym rises from 2.76 to 2.94, so the model has not achieved persona-invariance by becoming persona-blind, but keeps the role-play expressivity that makes personas worth assigning in the first place.
MMLU, IFEval and MT-Bench move by at most 0.3 points.

\section{Conclusion}
\label{sec:conclusion}

Robustness and fidelity look like competing objectives only under a uniform treatment of persona influence; the tension dissolves once one notices that they quantify over different personas.
\method makes that partition explicit and trainable by moving the unit of reward from a single response to a group of counterfactual rollouts, within which an invariance relation, a rank-correlation ordering, and an advantage floor can all be evaluated without an auxiliary reward model.
It is the only method in our comparison that improves robustness and fidelity together, at no cost in accuracy, role-play expressivity, or sycophancy.
Two findings outlive the method: aggregate persona statistics hide compensating flips and can rate a policy near-invariant while one decision in eight still moves, and any objective that rewards a rank statistic admits a degenerate optimum reached by performing worse where the ordering says one should.
Specifying what a persona should \emph{not} change turns out to require specifying what it should.


\section{Ethical Statement}
This work trains models to disregard socio-demographic attributes on questions with verifiable answers; two clarifications matter.
First, the scope is deliberate: we demand invariance only where the attribute is causally irrelevant.
On subjective or preference-elicitation tasks those attributes are informative, and applying \method there would suppress the variation such tasks exist to surface~\citep{santurkar2023opinions}; we neither train nor evaluate on them.
Second, reduced decision shift is not fairness: identities move the answer less after training, but the model has not stopped encoding the associated stereotypes~\citep{chen2025personavectors,cheng2023marked}.
All datasets are public, no human subjects were involved, and the persona pools~\citep{luz2025principled,gupta2024bias} enumerate demographic identities only to test for unwanted sensitivity.

\bibliography{custom}


\end{document}